\documentclass[11pt]{article}

\usepackage[preprint]{acl}

\usepackage{iftex}
\newif\ifruqarabic
\ifXeTeX\ruqarabictrue\fi
\ifLuaTeX\ruqarabictrue\fi

\ifruqarabic
\usepackage[english,bidi=default]{babel}
\usepackage{fontspec}

\IfFontExistsTF{texgyretermes-regular.otf}{%
  \babelfont{rm}[Extension=.otf,
                 UprightFont=texgyretermes-regular,
                 BoldFont=texgyretermes-bold,
                 ItalicFont=texgyretermes-italic,
                 BoldItalicFont=texgyretermes-bolditalic]{texgyretermes}}{%
\IfFontExistsTF{TeXGyreTermesX}{%
  \babelfont{rm}{TeXGyreTermesX}}{%
  \babelfont{rm}{TeX Gyre Termes}}}

\babelprovide[import]{arabic}

\IfFontExistsTF{Amiri-Regular.ttf}{%
\IfFontExistsTF{Amiri-Italic.ttf}{%
  \babelfont[*arabic]{rm}[Extension=.ttf,
                          UprightFont=Amiri-Regular,
                          BoldFont=Amiri-Bold,
                          ItalicFont=Amiri-Italic,
                          BoldItalicFont=Amiri-BoldItalic]{Amiri}}{%
  \babelfont[*arabic]{rm}[Extension=.ttf,
                          UprightFont=Amiri-Regular,
                          BoldFont=Amiri-Bold,
                          ItalicFont=Amiri-Slanted,
                          BoldItalicFont=Amiri-BoldSlanted]{Amiri}}}{%
\IfFontExistsTF{Amiri}{%
  \babelfont[*arabic]{rm}{Amiri}}{%
\IfFontExistsTF{Noto Sans Arabic}{%
  \babelfont[*arabic]{rm}{Noto Sans Arabic}}{%
  \babelfont[*arabic]{rm}{Geeza Pro}}}}

\newcommand{\arx}[2]{\foreignlanguage{arabic}{#1}}
\newcommand{\arxm}[2]{\mbox{\foreignlanguage{arabic}{#1}}}

\else
\usepackage[T1]{fontenc}
\usepackage{times}
\newcommand{\arx}[2]{\emph{#2}}
\newcommand{\arxm}[2]{\mbox{\emph{#2}}}

\GenericWarning{}{%
  ^^JCompiling with pdfLaTeX: Arabic examples are shown as transliteration.^^J%
  Switch to XeLaTeX/LuaLaTeX/Tectonic for Arabic script.^^J}
\fi

\usepackage{microtype}
\usepackage{booktabs}
\usepackage{amsmath}
\usepackage{graphicx}
\usepackage{array}
\usepackage{tikz}
\usetikzlibrary{arrows.meta,positioning,fit,backgrounds,calc}

\makeatletter
\ifacl@anonymize
  \newcommand{\titleprefix}{}
  
  \newcommand{\rung}[1]{\texttt{ar-#1}}
\else
  \newcommand{\titleprefix}{RuqLM: }
  
  \newcommand{\rung}[1]{\texttt{ruq-#1}}
\fi
\makeatother

\title{\titleprefix What Scales in a Small Arabic Language Model?\\
       Surface Form and Lexical Diversity Saturate, Entity Persistence Scales}

\author{Ruqiya Bin Safi \\
  \url{https://orcid.org/0000-0001-9696-379X} \\
  Models: \url{https://huggingface.co/Ruqiya/ruqlm} \\
  Demo: \url{https://ruqlm.web.app} \\}

\begin{document}
\maketitle

\begin{abstract}
\noindent
In small English language models trained on synthetic stories, local grammar converges before narrative consistency. It is not obvious that Arabic follows the same order: clitics, gender agreement, and positional letter forms make individual words harder to form, and LLM judges give near-ceiling scores on short fluent stories that mask gradual scaling effects. We train a series of small Arabic Transformers from scratch on synthetic Modern Standard Arabic stories at a fixed token budget, repeating all runs across random seeds on Apple Silicon and Google Cloud TPU alongside n-gram and learning-rate controls. Instead of judge rubrics, we apply rule-based checks for local form (positional spelling, gender agreement, and length-normalized lexical diversity) and for character persistence across a story. Across every seed and both hardware platforms, lexical diversity, spelling, and local agreement already plateau at the smallest model size, and an n-gram baseline handles them as well. Sustaining named characters past their first mention improves steadily as models grow, without copying training text. With fixed data, extra capacity goes toward tracking entities across clauses rather than broadening vocabulary or fixing local word form.
\end{abstract}

\section{Introduction}

\subsection{The open question}

Scaling laws relate cross-entropy loss smoothly to model size and training tokens \citep{kaplan2020scaling,hoffmann2022training,muennighoff2023scaling}, but aggregate loss does not tell us which linguistic skills drive that improvement. On English synthetic stories, TinyStories \citep{eldan2023tinystories} showed that Transformers of a few million parameters produce fluent narrative and found under GPT-4 grading that local grammar plateaus earlier than plot consistency, matching developmental patterns on English minimal-pair benchmarks \citep{warstadt2020blimp,zhang2021need,warstadt2023babylm}.

Testing whether Arabic follows the same order runs into two practical obstacles. First, Arabic words carry heavier local morphology than English. Even in unvocalized Modern Standard Arabic (MSA), where short vowels and most case endings are unwritten, a model must enforce gender and number agreement across demonstratives, verbs, and adjectives, attach proclitics and pronominal enclitics to stems, and respect positional letter forms for \emph{hamza} carriers, \emph{t\=a\/' marb\=u\d{t}ah}, and \emph{alif maq\d{s}\=urah} \citep{habash2010introduction}. Second, standard LLM judges introduce API drift and leniency bias \citep{zheng2023judging}: when compared against blinded human ratings on our story domain (\S\ref{sec:judge}), a large LLM judge assigns the maximum score to every story on both grammar and consistency while systematically overrating creativity. Tracking gradual improvements across small models requires direct, rule-based checks.

\subsection{Contributions}

\begin{enumerate}\itemsep1pt
\item \textbf{Cross-hardware Arabic scaling ladder and controls (\S\ref{sec:setup}).} We build a quality-filtered synthetic MSA story corpus, train a five-rung Transformer ladder from sub-million to thirty-million parameters from scratch under a fixed token budget with an in-domain Arabic BPE tokenizer, and replicate all five rungs across three random seeds on Apple Silicon and Google Cloud TPU alongside an n-gram baseline and a small-width learning-rate control.
\item \textbf{Human-calibrated, rule-based diagnostics (\S\ref{sec:eval}).} After showing that a standard LLM rubric saturates at the ceiling against human ratings, we pair positional spelling and syntactically locked gender-agreement checks with length-normalized lexical diversity (MATTR-50 and Stem-MATTR-50) and a clitic-aware character-persistence tracker verified by manual audit.
\item \textbf{Separation between surface form and entity tracking (\S\ref{sec:results}).} Across all three seeds and both hardware platforms, lexical diversity and local orthographic and agreement accuracy already plateau at the smallest Transformer rung and in the n-gram baseline. Character abandonment, by contrast, drops more than threefold from the smallest to the largest model without verbatim corpus copying, and remains much higher in the smallest model even after tuning its learning rate.
\end{enumerate}

\section{Related Work}

\paragraph{Scaling laws and repeated-data training.}
Under Chinchilla's compute-optimal ratio of roughly twenty tokens per parameter \citep{kaplan2020scaling,hoffmann2022training}, a corpus of twelve million tokens places sub-million models near the single-pass frontier and larger rungs in the multi-epoch regime. \citet{muennighoff2023scaling} show that repeating text for up to six epochs continues to lower loss before returns diminish; holding total training exposure fixed at six epochs lets us isolate parameter capacity on identical text. A single learning rate can under-train narrow layers \citep{yang2022tensor} and sharp scoring thresholds can create artificial jumps \citep{schaeffer2023emergent}, so we combine continuous error rates with bootstrap intervals, multi-seed retraining across two hardware backends \citep{biderman2023pythia}, and a tuned learning-rate control at the smallest width.

\paragraph{Linguistic trajectories in small models.}
TinyStories \citep{eldan2023tinystories} and English developmental benchmarks such as BLiMP \citep{warstadt2020blimp}, data-scale probes \citep{zhang2021need}, and BabyLM \citep{warstadt2023babylm} show that local syntax converges with far less data and capacity than discourse coherence. We test whether the same order holds in open-ended Arabic generation using rule-based checks rather than GPT-4 rubrics.

\paragraph{Arabic LMs, morphology, and tokenization.}
Public Arabic encoders (AraBERT, \citealp{antoun2020arabert}; ARBERT and MARBERT, \citealp{abdulmageed2021arbert}) and generative models (AraGPT2, \citealp{antoun2021aragpt2}; JASMINE, \citealp{nagoudi2023jasmine}; Jais, \citealp{sengupta2023jais}; AceGPT, \citealp{huang2024acegpt}; ALLaM, \citealp{bari2024allam}) target hundreds of millions to tens of billions of parameters rather than controlled sub-30M scaling experiments. Multilingual subword vocabularies \citep{sennrich2016neural} over-segment Arabic words \citep{rust2021good}, so we train a compact in-domain BPE. Full morphological analyzers rely on large lexicons and taggers (MADAMIRA, \citealp{pasha2014madamira}; CAMeL Tools, \citealp{obeid2020camel}; \citealp{habash2007morphology,habash2010introduction}); our surface checks instead target high-precision, zero-dependency error detection in unvocalized text.

\paragraph{Entity tracking and lexical diversity.}
Centering theory \citep{grosz1995centering} and entity-grid models \citep{barzilay2008modeling} connect narrative coherence to entity continuity, which neural language models often lose over long spans \citep{kim2023entity}. For vocabulary breadth, sliding-window MATTR \citep{covington2010cutting} and MTLD \citep{mccarthy2010mtld} remove raw TTR's dependence on text length without relying on LLM judges \citep{zheng2023judging}.

\section{Corpus, Tokenizer, and Scaling Ladder}\label{sec:setup}

\begin{figure*}[t]\centering
\resizebox{\textwidth}{!}{%
\begin{tikzpicture}[
  font=\footnotesize,
  node distance=3.2mm,
  box/.style={draw,rounded corners=1.6pt,align=center,inner sep=2.6pt,
              minimum height=6.2mm,line width=0.55pt},
  teach/.style={box,fill=teal!8,draw=teal!55},
  data/.style={box,fill=black!4,draw=black!35},
  model/.style={box,fill=olive!13,draw=olive!60},
  ax/.style={box,fill=white,draw=black!45},
  ar/.style={-{Stealth[length=2.0mm,width=1.5mm]},line width=0.7pt,
             draw=black!75,shorten >=0.5pt}]

\node[teach] (allam) {ALLaM-2 7B};
\node[teach,below=1.6mm of allam] (qwen) {Qwen3.6-27B};
\node[teach,below=1.6mm of qwen] (llama) {Llama-3.3-70B};

\node[data] (checks) at ($(qwen.east)+(14mm,0)$)
     {corpus gates\\\scriptsize G1: script \& trunc.\\\scriptsize G2: opening dedup};
\node[data,right=7mm of checks] (corpus) {50k MSA stories\\\scriptsize 12.8M train tokens\\\scriptsize 8{,}192 BPE vocab};
\node[model,right=13mm of corpus] (models) {5 Transformer rungs\\\scriptsize 0.74M--29.89M $\times$ 3 seeds (MPS \& TPU)\\\scriptsize + 5-gram \& high-LR controls};

\node[ax,above right=1.0mm and 8mm of models] (m1)
     {Axis 1: surface form \& MATTR-50\\\scriptsize\itshape plateaus at smallest scale (and 5-gram)};
\node[ax,below right=1.0mm and 8mm of models] (m2)
     {Axis 2: entity persistence\\\scriptsize\itshape improves $>3\times$ across capacity};

\draw[ar] (allam.east) to[out=0,in=150] (checks.west);
\draw[ar] (qwen.east)  -- (checks.west);
\draw[ar] (llama.east) to[out=0,in=210] (checks.west);
\draw[ar] (checks) -- (corpus);
\draw[ar] (corpus) -- node[above,font=\scriptsize]{G3: 76.8M}
  node[below,font=\scriptsize\itshape,black!65]{(6 epochs)} (models);
\draw[ar] (models.east) to[out=22,in=180]  (m1.west);
\draw[ar] (models.east) to[out=-22,in=180] (m2.west);

\node[above=0.9mm of allam,font=\scriptsize\itshape,black!55] {teachers (structured seeds)};
\node[above=0.9mm of models,font=\scriptsize\itshape,black!55] {from-scratch students};
\end{tikzpicture}}
\caption{Pipeline overview. Three teacher models generate stories from structured nine-slot prompts; gates G1 and G2 filter script noise, incomplete endings, and repetitive openings. Under fixed token budget G3, five student sizes (plus controls) train from scratch across Apple MPS and Google Cloud TPU v5e and are evaluated on two rule-based axes.}
\label{fig:pipeline}
\end{figure*}
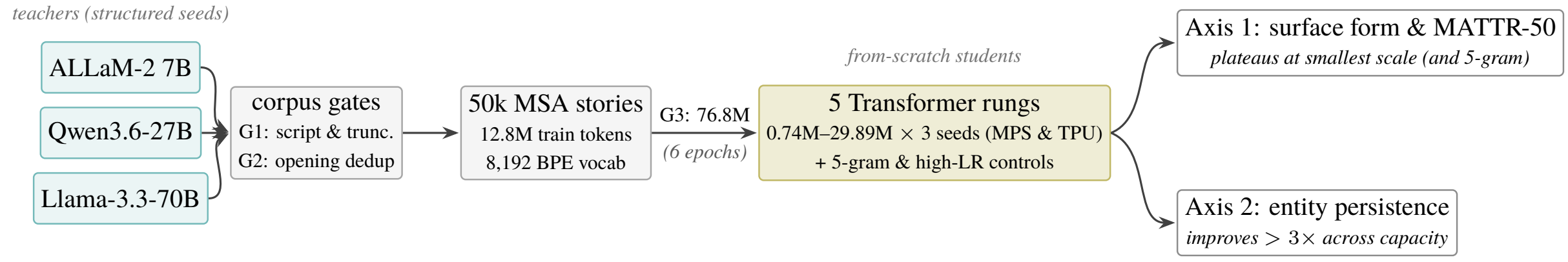

\subsection{Synthetic Arabic story corpus}

Web-scraped Arabic mixes dialects, news, and classical prose, which overwhelms sub-30M models before scaling trends can be measured. Following the narrow-domain strategy of TinyStories, we build a controlled corpus of 50{,}003 simplified, unvocalized MSA children's stories (12.8M training tokens; Figure~\ref{fig:pipeline}). Each story is prompted from a unique combination of nine narrative slots covering character roles, setting, plot arc, moral, prose style, and target length, while explicitly forbidding stock fairy-tale openings (\arx{في يوم من الأيام، كان يا مكان، ذات يوم}{f\=i yawm min al-ayy\=am, k\=ana y\=a mak\=an, dh\=ata yawm}) and instructing the teacher to keep character names consistent.

Stories were generated primarily by \textbf{ALLaM-2 7B} \citep{bari2024allam} and \textbf{Qwen3.6-27B} \citep{qwen2026}, alongside an initial batch from \textbf{Llama-3.3-70B} \citep{grattafiori2024llama3}. Three automated gates enforce corpus hygiene before pretraining: \textbf{G1} discards truncated outputs, missing terminal punctuation, or foreign-script leakage; \textbf{G2} removes exact duplicates and caps repeated eight-word openings so models cannot memorize a handful of story starters; and \textbf{G3} freezes the training budget at six epochs (76.8M tokens) across every model size. Full corpus statistics and teacher breakdowns appear in Appendix~\ref{app:corpus} (Table~\ref{tab:corpus}).

\subsection{In-domain Arabic BPE tokenizer}

At sub-million parameter scales, vocabulary size is an architectural bottleneck: a 32K multilingual embedding table would consume nearly three times the entire parameter budget of our smallest model. We therefore train a compact 8{,}192-type byte-level BPE tokenizer \citep{sennrich2016neural} directly on the story domain. Normalization applies Unicode NFC and strips decorative \emph{tatweel} and optional short-vowel diacritics (\emph{tashk\=il}), while preserving all \emph{hamza} carriers (\arxm{أ إ آ ؤ ئ}{' i \=a w-' y-'}), \emph{t\=a\/' marb\=u\d{t}ah} (\arxm{ة}{-ah}), and \emph{alif maq\d{s}\=urah} (\arxm{ى}{-\=a}). On held-out stories, the tokenizer averages \textbf{1.41 tokens per word}, roughly half the fragmentation of general multilingual tokenizers on Arabic. Stories wrapped in \texttt{<s>}$\dots$\texttt{</s>} markers are packed into contiguous 512-token blocks.

\subsection{Models, training, and controls}

\begin{table}[t]\centering\footnotesize
\resizebox{\columnwidth}{!}{%
\begin{tabular}{@{}lrrrrrrr@{}}
\toprule
Model & $d$ & $L$ & $H$ & Params & $\mathcal{L}_{42}$ & $\mathcal{L}_{1337}$ & $\mathcal{L}_{2026}^{\text{TPU}}$ \\
\midrule
\rung{0.7m} & 64  & 4 & 4 & 0.74M  & 3.67 & 3.67 & 3.67 \\
\rung{2m}   & 128 & 4 & 4 & 1.90M  & 3.10 & 3.12 & 3.14 \\
\rung{5m}   & 256 & 4 & 4 & 5.31M  & 2.74 & 2.74 & 2.73 \\
\rung{15m}  & 384 & 6 & 6 & 13.77M & 2.53 & 2.56 & 2.54 \\
\rung{30m}  & 512 & 8 & 8 & 29.89M & 2.46 & 2.48 & 2.47 \\
\midrule
\rung{0.7m}\textsubscript{lr2e-3} & 64 & 4 & 4 & 0.74M & 3.47 & --- & --- \\
\bottomrule
\end{tabular}}
\caption{Transformer ladder and held-out validation loss ($\mathcal{L}$) across Apple MPS (seeds 42, 1337) and Google Cloud TPU v5e (seed 2026).}
\label{tab:models}
\end{table}

Each neural model is a decoder-only Transformer with pre-RMSNorm, RoPE \citep{su2024roformer}, SwiGLU feed-forward blocks \citep{shazeer2020glu}, a 512-token context window, and tied input--output embeddings (Table~\ref{tab:models}). The first three rungs (\rung{0.7m} to \rung{5m}) keep depth fixed at four layers while quadrupling hidden width, isolating width effects before depth increases to six and eight layers in \rung{15m} and \rung{30m}.

Every rung trains from scratch on the exact same 76.8M-token budget in \texttt{float32} with AdamW and cosine learning-rate decay (full hyperparameters in Appendix~\ref{app:train}). To ensure our findings do not depend on random initialization or hardware-specific floating-point execution, we train two complete five-rung ladders on Apple Silicon (\texttt{MPS}, seeds 42 and 1337) and a third complete ladder via PyTorch/XLA on a Google Cloud TPU v5e chip (seed 2026, finishing all five rungs in under an hour). We also include two controls: a token-level \textbf{5-gram backoff baseline} estimated on the exact same tokenized training split, which tests what local token statistics alone can solve, and a \textbf{high-learning-rate smallest-model control} (\rung{0.7m}\textsubscript{lr2e-3}), which tests whether narrow models simply need a larger step size \citep{yang2022tensor}.

\section{Two-Axis Evaluation Framework}\label{sec:eval}

\subsection{Why not an LLM judge?}\label{sec:judge}

\begin{table}[t]\centering\footnotesize
\resizebox{\columnwidth}{!}{%
\begin{tabular}{@{}lcccc@{}}
\toprule
Rubric axis & Human & Judge (70B) & $\Delta$ & Spearman $\rho$ \\
\midrule
Grammar     & 4.96 & 5.00 & $+0.04$ & 0.000 \\
Consistency & 4.90 & 5.00 & $+0.10$ & 0.000 \\
Vocabulary  & 4.90 & 4.42 & $-0.48$ & 0.193 \\
Plot        & 4.88 & 4.88 & $\phantom{+}0.00$ & 0.336 \\
Creativity  & 3.18 & 4.66 & $+1.48$ & 0.115 \\
\midrule
Mean        & 4.56 & 4.79 & $+0.23$ & 0.129 \\
\bottomrule
\end{tabular}}
\caption{Blinded human ratings vs.\ \texttt{Llama-3.3-70B} ($T{=}0$, 1--5 rubric) on 50 random corpus stories.}
\label{tab:judge}
\end{table}

Before designing custom metrics, we tested whether a standard 1--5 LLM rubric can resolve quality differences in this domain. A native Arabic annotator rated 50 random stories blinded to model scores, which we compared against greedy \texttt{Llama-3.3-70B} evaluations (Table~\ref{tab:judge}). The judge assigns a flat $5.00$ to every story on both grammar and consistency (producing zero rank correlation with human ratings and missing subtle character drift) while inflating creativity by nearly a point and a half. Although a coarse rubric might flag completely broken text, ceiling compression makes it insensitive to gradual improvements across fluent models, so we turn to direct rule-based checks.

\subsection{Axis 1: Surface form, agreement, and lexical diversity}\label{sec:morph}

Axis~1 measures word-level form and vocabulary variety on normalized Arabic text.

\paragraph{Positional orthography.}
Five deterministic rules count unambiguous MSA character-placement errors: non-final \emph{t\=a\/' marb\=u\d{t}ah} (\arxm{ة}{-ah}), non-final \emph{alif maq\d{s}\=urah} (\arxm{ى}{-\=a}), word-initial \arxm{ؤ}{'} or \arxm{ئ}{'}, three identical consecutive letters (such as \arxm{كتاااب}{kt\=a\=a\=ab}), and detached definite-article tokens (\arxm{ال}{al}).

\paragraph{Syntactically locked gender agreement.}
Naive suffix heuristics fail badly in unvocalized Arabic: inanimate broken plurals take feminine-singular agreement (\arxm{هذه الكتب}{h\=adhihi al-kutub}), unmarked feminine nouns such as \arxm{شمس}{shams} lack \arxm{ة}{-ah}, and dual-gender nouns (\arxm{طريق}{\d{t}ar\=iq}) accept either gender. We favor precision over recall by checking curated singular lexicons across three syntactically locked contexts (lexicon details in Appendix~\ref{app:rules}):
\begin{itemize}\itemsep1pt
\item \textbf{Demonstrative--noun:} \arxm{هذا/هذه}{h\=adh\=a/h\=adhihi} immediately preceding an unambiguous singular noun.
\item \textbf{Head-locked definite noun--adjective:} \arxm{الـ}{al-}Noun $+$ \arxm{الـ}{al-}Adjective restricted to clause-initial or post-prepositional positions, which blocks construct-state (\emph{i\d{d}\=afah}) false alarms such as \arxm{ضوء الشمس الدافئ}{\d{d}aw' al-shams al-d\=afi'} (``warm\textsubscript{M} light\textsubscript{M} of the sun\textsubscript{F}'').
\item \textbf{Intransitive VSO verb--subject:} past intransitive verb pairs (\arxm{ذهب/ذهبت}{dhahaba/dhahabat}, \arxm{نام/نامت}{n\=ama/n\=amat}) immediately before a definite animate singular subject, avoiding transitive object confounds like \arxm{رأت الأرنب}{ra'at al-arnab} (``[she] saw\textsubscript{F} the rabbit\textsubscript{M}'').
\end{itemize}

\begin{figure}[t]\centering
\includegraphics[width=\columnwidth]{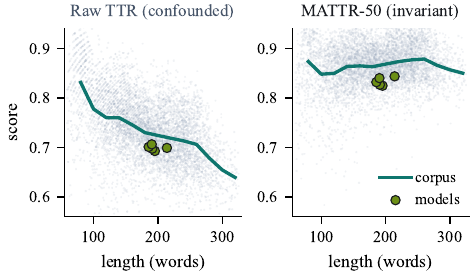}
\caption{Lexical diversity vs.\ story length. \textbf{Left:} raw per-story TTR drops with length. \textbf{Right:} sliding-window MATTR-50 removes the length bias; all five Transformer rungs (lime) cluster together just below the corpus.}
\label{fig:length}
\end{figure}

\paragraph{Length-normalized lexical diversity.}
Because raw type--token ratio (TTR) automatically penalizes longer stories (Figure~\ref{fig:length}, left), we measure vocabulary breadth with \textbf{MATTR-50} \citep{covington2010cutting} over 50-word sliding windows (Figure~\ref{fig:length}, right), alongside \textbf{Stem-MATTR-50} (which strips common Arabic proclitics and pronominal suffixes before computing window diversity), within-story phrase repetition, and opening uniqueness.

\subsection{Axis 2: Entity persistence and manual audit}\label{sec:coh}

Axis~2 tests whether a model remembers the characters it introduces. We extract character names introduced through explicit naming phrases (\arx{يدعى، تدعى، يسمى، تسمى، اسمه، اسمها}{yud`\=a, tud`\=a, yusamm\=a, tusamm\=a, ismuhu, ismuh\=a}~$X$) and count subsequent mentions of $X$ using clitic-aware word boundaries that recognize attached prepositions and conjunctions (\arxm{و، ف، ب، ل، ك، ال}{wa-, fa-, bi-, li-, ka-, al-}) without matching unrelated substrings. Our primary discourse metric is the \textbf{character abandonment rate}: the fraction of introduced characters mentioned only once in the entire story.

A manual audit of 100 generated stories across the five model sizes (Appendix~\ref{app:rules}) confirmed that the extractor locates named entities reliably and clarified what changes with scale. In the smallest models, single-mention flags reflect genuine narrative drift: a protagonist is named in the opening sentence and immediately replaced by unintroduced characters. By the 30M rung (as in the training corpus), the small remaining fraction of single-mention names mostly reflects \textbf{definite-role coreference}: for example, introducing a rabbit named \arxm{ميرد}{M\=ird} once and referring to him throughout the rest of the story as \arxm{الأرنب}{al-arnab} (``the rabbit''). Our measured drop in abandonment is therefore a conservative lower bound on actual entity tracking.

\subsection{Evaluation protocol}\label{sec:protocol}

Each model and baseline generates 300 story continuations from ten neutral three-word Arabic prompts that contain no banned fairy-tale openings and no pre-named characters (such as \arxm{في قرية صغيرة}{f\=i qaryah \d{s}a\dot{g}\=irah}, ``In a small village''; full prompt list and decoding settings in Appendix~\ref{app:protocol}). Models decode up to natural end-of-story completion, and we additionally check fixed-horizon prefixes and verbatim corpus overlap to rule out length or memorization artifacts.

\section{Results}\label{sec:results}

\begin{figure*}[t]\centering
\includegraphics[width=\textwidth]{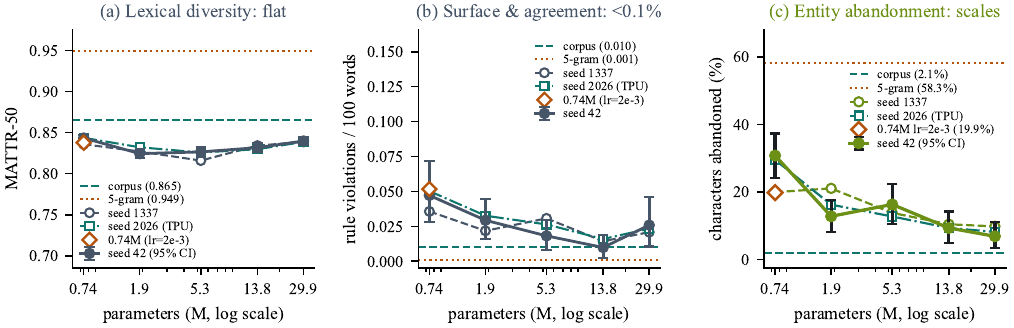}
\caption{Surface form vs.\ entity tracking across $40\times$ model scale at a fixed 76.8M-token budget for Apple MPS seeds 42 (filled, 95\% bootstrap CIs) and 1337 (open circles) and Google Cloud TPU v5e seed 2026 (open squares), alongside the corpus (teal dashed), 5-gram baseline (orange dotted), and tuned-LR 0.74M control (diamond). \textbf{(a)}~Lexical diversity (MATTR-50) stays flat. \textbf{(b)}~Orthographic and gender-agreement errors remain near zero across all scales. \textbf{(c)}~Character abandonment drops steadily with model capacity across all three seeds.}
\label{fig:separation}
\end{figure*}

\begin{table}[t]\centering\footnotesize
\resizebox{\columnwidth}{!}{%
\begin{tabular}{@{}lrrrrr@{}}
\toprule
System & MATTR-50 & Stem-M & Surf.\ Err & Aband.\ (\%) & Mentions \\
\midrule
5-gram baseline      & 0.949 & 0.939 & 0.001 & 58.3 & 1.6 \\
\midrule
\rung{0.7m} (0.74M)  & 0.841 & 0.824 & 0.044 & 26.8 & 8.0 \\
\rung{2m} (1.90M)    & 0.828 & 0.806 & 0.028 & 16.8 & 10.5 \\
\rung{5m} (5.31M)    & 0.823 & 0.798 & 0.025 & 14.3 & 9.5 \\
\rung{15m} (13.77M)  & 0.832 & 0.808 & 0.013 &  9.8 & 10.5 \\
\rung{30m} (29.89M)  & 0.839 & 0.814 & 0.023 &  8.3 & 9.9 \\
\midrule
\rung{0.7m}\textsubscript{lr2e-3} & 0.838 & 0.818 & 0.052 & 19.9 & 8.8 \\
\emph{Training corpus} & \emph{0.865} & \emph{0.838} & \emph{0.010} & \emph{2.1} & \emph{9.8} \\
\bottomrule
\end{tabular}}
\caption{Three-seed mean scaling summary across Apple MPS and Google Cloud TPU v5e ($N{=}300$ stories per checkpoint). Surf.\ Err: combined orthographic and gender-agreement violations per 100 words; Aband.: single-mention abandoned characters; Mentions: mean mentions per introduced character. Per-seed CIs and full breakdowns are in Appendix~\ref{app:tables}.}
\label{tab:summary}
\end{table}

\subsection{Lexical diversity and surface form saturate early}\label{sec:res-lex}

Validation loss drops substantially across the forty-fold increase in model size (Table~\ref{tab:models}), yet \textbf{active lexical diversity does not grow with scale} (Figure~\ref{fig:separation}a, Table~\ref{tab:summary}). Three-seed mean MATTR-50 at the 30M rung matches the sub-million 0.74M model almost identically, and stripping clitics via Stem-MATTR-50 reveals the same flat line just below the training corpus. The 5-gram baseline actually scores higher on window diversity than every Transformer, not because its vocabulary is richer, but because a five-token memory wanders across unrelated scenes without repeating character or topic words.

Local Arabic spelling and gender agreement likewise saturate at the bottom of the ladder (Figure~\ref{fig:separation}b). Across all fifteen ladder checkpoints, combined orthographic and agreement violations stay at or below one error per two thousand words (over $99.95\%$ word-level accuracy), and the 5-gram baseline commits virtually none. Inspecting individual error types (Appendix Table~\ref{tab:rulebreak}) shows why: the in-domain BPE vocabulary completely eliminates illegal word-initial \emph{hamza} carriers across all $4{,}800$ neural stories, leaving only rare mid-word subword joins and occasional demonstrative or verb--subject slips at the smallest scale.

\subsection{Entity persistence scales with capacity}\label{sec:res-coh}

\begin{table*}[t]\centering\footnotesize
\begin{tabular}{@{}lp{6.8cm}p{6.7cm}@{}}
\toprule
Rung & Generated Arabic excerpt (prompt \#10: \arxm{في قرية صغيرة}{f\=i qaryah \d{s}a\dot{g}\=irah}) & English gloss \& entity tracking diagnosis \\
\midrule
\rung{0.7m} &
{\raggedleft\arx{في قرية صغيرة وجميلة، كان هناك ولد ولد صغير يدعى مهند. في يوم من الأيام، سمع الجد صوتا مفاجئا... ظن الجد أن الجد ينظر إليها، لكن أحمد لم يفهم... وعلمت الجدة والخباز درسا مهما عن الوفاء.}{f\=i qaryah \d{s}a\dot{g}\=irah... walad yud`\=a Muhannad...}\par} &
``\dots there was a small [boy] boy named \textbf{Muhannad} [$1\times$]. One day [stock phrase retained from corpus], the grandfather heard a sound\dots\ thought the grandfather was looking at her, but \textbf{Ahmad} [unintroduced] did not understand\dots\ the grandmother and baker learned a lesson.'' \emph{Orthography intact; protagonist dropped immediately.} \\[2pt]
\rung{5m} &
{\raggedleft\arx{في قرية صغيرة بالقرب من غابة كثيفة، كان هناك خروف صغير يدعى عيسو... وجدوا صاحب الكرة، وهو أرنب صغير يدعى أحمد... علم دبو أن أليف وأصدقاؤه يحتاجون إليه... وافق أحمد والأطفال على الذهاب...}{f\=i qaryah \d{s}a\dot{g}\=irah... khar\=uf yud`\=a `\=Is\=u...}\par} &
``\dots there was a little lamb named \textbf{Isu} [$5\times$]\dots\ a little rabbit named \textbf{Ahmad} [$7\times$]\dots\ \textbf{Dubbu} learned that \textbf{Alif} [both unintroduced] needed him\dots\ \textbf{Ahmad} and the children agreed\dots'' \emph{Sustains both protagonists across clauses, with brief mid-story drift.} \\[2pt]
\rung{30m} &
{\raggedleft\arx{في قرية صغيرة بالقرب من غابة كثيفة، كان هناك صياد يدعى سالم... وجد سالم سمكة كبيرة... كانت السمكة تدعى سامية... اقترب سالم من سامية وقال لها: يا سامية... منذ ذلك اليوم، أصبح سالم وسامية أصدقاء مقربين.}{f\=i qaryah \d{s}a\dot{g}\=irah... \d{s}ayy\=ad yud`\=a S\=alim...}\par} &
``\dots a fisherman named \textbf{Salim} [$17\times$] found a large fish named \textbf{Samiya} [$12\times$]\dots\ \textbf{Salim} approached \textbf{Samiya}\dots\ from that day, \textbf{Salim} and \textbf{Samiya} became close friends.'' \emph{Two-entity state sustained start to finish.} \\
\bottomrule
\end{tabular}
\caption{Matched continuations from prompt \arxm{في قرية صغيرة}{f\=i qaryah \d{s}a\dot{g}\=irah} (``In a small village'') across three model scales.}
\label{tab:qual}
\end{table*}

\begin{figure*}[t]\centering
\includegraphics[width=\textwidth]{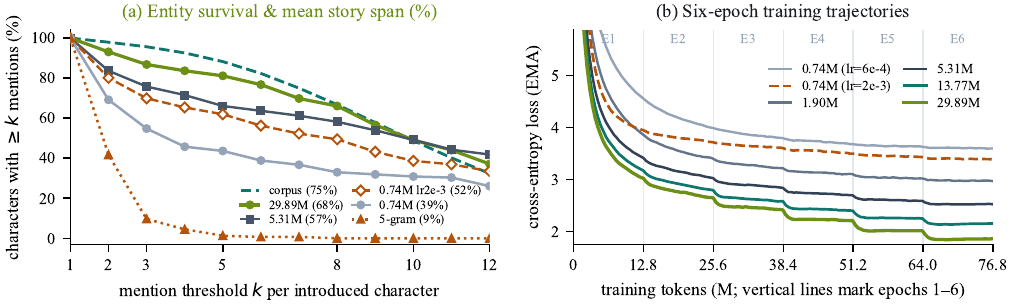}
\caption{\textbf{(a)}~Character survival $P(\text{mentions} \ge k)$ across mention thresholds $k$, with mean first-to-last mention span (\% of story length) in parentheses: larger models lift the entire survival curve rather than only clearing $k{=}2$. \textbf{(b)}~Smoothed training loss across six epochs; raising the 0.74M learning rate (coral dashed) speeds optimization yet plateaus well above wider and deeper rungs.}
\label{fig:dynamics}
\end{figure*}

In sharp contrast to local word form, \textbf{discourse entity tracking improves steadily with model size} (Figure~\ref{fig:separation}c, Table~\ref{tab:summary}). The 5-gram baseline forgets more than half of the characters it introduces after a single mention. Across the Transformer ladder, three-seed mean character abandonment falls more than threefold from \rung{0.7m} ($26.8\%$) to \rung{30m} ($8.3\%$), while average mentions per character rise to match the training stories. Because the first three rungs share the same four-layer depth, the steep drop between \rung{0.7m} and \rung{5m} shows that widening a shallow network already cuts character abandonment nearly in half before deeper layers reduce it further.

Figure~\ref{fig:dynamics}a confirms that this gain is not a threshold artifact of counting two mentions instead of one \citep{schaeffer2023emergent}: scaling lifts the entire character-survival distribution across higher mention counts and nearly doubles the narrative span over which characters remain active, with \rung{30m} matching the tail of the training corpus on recurring protagonists. Table~\ref{tab:qual} illustrates what this looks like in actual Arabic prose from the same prompt: \rung{0.7m} writes clean, grammatical words but forgets its protagonist \arxm{مهند}{Muhannad} after one sentence and hallucinates unintroduced names; \rung{5m} keeps its main characters alive with brief mid-story drift; and \rung{30m} sustains a two-character dialogue between \arxm{سالم}{S\=alim} and \arxm{سامية}{S\=amiyah} from opening to moral.

\subsection{Cross-hardware replication (MPS \& TPU) and controls}\label{sec:seed2}

Repeating the full ladder across two seeds on Apple Silicon (\texttt{MPS}) and a third seed on Google Cloud TPU v5e (\texttt{PyTorch/XLA}) shows that this split is independent of both random initialization and hardware backend. Held-out validation losses agree within a few hundredths of a nat across Apple MPS and Cloud TPU at every rung (Table~\ref{tab:models}). On the TPU v5e run, character abandonment decreases at every single step of the ladder while MATTR-50 remains flat, and seed-to-seed variance shrinks fourfold as models grow, confirming that minor adjacent-rung fluctuations in single runs reflect small-model initialization noise around a smooth trend (full per-seed table and $p$-values in Appendix Table~\ref{tab:seed2}).

The control experiments rule out three alternative explanations:
\begin{itemize}\itemsep1pt
\item \textbf{Small-width optimization:} Raising the learning rate of \rung{0.7m} speeds up six-epoch loss convergence (Figure~\ref{fig:dynamics}b) and lowers its abandonment rate toward $20\%$, confirming that narrow widths benefit from larger step sizes \citep{yang2022tensor}, yet it still plateaus far above the wider models without changing lexical diversity.
\item \textbf{Generation length:} Slicing generated stories to a fixed token prefix leaves the scaling curve intact (Appendix Table~\ref{tab:seed2}).
\item \textbf{Corpus memorization:} Despite six training epochs, verbatim twelve-word overlap with the 50k training corpus stays below one-tenth of a percent even at \rung{30m} (Appendix Table~\ref{tab:coh}), showing that larger models track characters across novel combinations rather than replaying memorized stories.
\end{itemize}

\section{Discussion}

The 5-gram baseline clarifies why Arabic surface form saturates so much earlier than narrative coherence. Once an in-domain BPE vocabulary captures frequent MSA stems and clitic combinations, positional letter placement and adjacent gender agreement reduce to short-range constraints spanning two to five subwords. Even a count-based 5-gram model satisfies these local patterns while failing completely to hold a character in memory across clauses. Keeping a named protagonist active through dialogue and plot turns requires maintaining entity state across a full context window, a capability that grows steadily with hidden width and layer depth.

For building small domain-specific Arabic models, this separation suggests a clear division of roles between data and parameters. Because sliding-window vocabulary diversity sits slightly below the training corpus across the entire forty-fold parameter range, making outputs lexically richer calls for broader training text rather than larger layers. Adding parameters on a fixed dataset instead buys discourse stability, an improvement that deterministic entity checks measure directly on fluent prose where standard LLM-judge rubrics are already pinned at the ceiling.

\section{Conclusion}

Across five Arabic Transformers trained from scratch at a fixed token budget and replicated across three random seeds on Apple Silicon and Google Cloud TPU v5e, length-normalized lexical diversity, positional spelling, and local gender agreement already plateau at sub-million scale and even in a 5-gram baseline. Discourse entity persistence, by contrast, improves more than threefold across model capacity without verbatim corpus copying, holding up across hardware backends, small-width learning-rate tuning, and horizon-truncation checks. Closing the remaining gap to the training stories points toward richer corpus diversity and coreference-aware evaluation.

\section*{Limitations}

\paragraph{Linguistic scope of surface checks.}
Both our corpus and models use unvocalized MSA (\texttt{strip\_diacritics=True}), matching everyday Arabic print while omitting short-vowel case endings (\emph{i`r\=ab}) and internal vocalic templates. Our gender-agreement rules also prioritize precision over recall by restricting evaluation to closed singular lexicons, head-locked definite adjectives, and intransitive VSO clauses. Broken-plural agreement, long-distance cross-clause agreement, and root--pattern productivity require studies pairing vocalized text with full morphological analyzers \citep{obeid2020camel}.

\paragraph{Explicit introduction frames and coreference.}
Axis~2 tracks characters introduced through explicit naming phrases, leaving implicit role-only protagonists unmeasured. While surface stem matching locates named entities with high precision in manual audit (\S\ref{sec:coh}), it treats subsequent definite-noun references (such as \arxm{الأرنب}{al-arnab}) and rare accusative \emph{tanw\=in-alif} suffixes as non-mentions, placing a conservative floor on measured abandonment in both the corpus and \rung{30m}.

\paragraph{Scaling regime and domain.}
With unique text and total training tokens held constant, larger models train in a multi-epoch regime, so we make no compute-optimal frontier claims. Three seeds across Apple MPS and Cloud TPU v5e capture initialization and backend variance without estimating large-sample seed distributions; our 50-story judge check used a single native annotator to test ceiling compression rather than inter-rater reliability; and all checkpoints are base story continuers untested on natural or dialectal Arabic benchmarks.

\section*{Ethics Statement}

\paragraph{Synthetic data and bias.}
The corpus contains no human-authored text or personal identifiers. Teacher models (ALLaM-2 7B, Qwen3.6-27B, and Llama-3.3-70B) can still pass along social and occupational gender stereotypes. Our automated gates filter script noise, truncation, and repetitive openings rather than social bias; released checkpoints and code are research artifacts for studying small-model scaling and are not intended for user-facing deployment.

\paragraph{Compute footprint.}
Two seed ladders, the high-LR control, and evaluations ran on a single Apple M2 Max laptop ($\approx 11$ hours total), while the third five-rung ladder trained on a single Google Cloud TPU v5e chip in $49$ minutes. Synthetic corpus generation used hosted inference APIs whose external energy draw cannot be metered directly.

\section*{Availability}

\makeatletter
\ifacl@anonymize
  The tokenizer, all 16 checkpoints (three seed ladders across MPS and TPU v5e plus the high-LR control in safetensors, and full-precision ONNX exports), the 5-gram baseline, evaluation scripts, seed generator, and all measurement JSONs are included in the code/data release under Apache-2.0 (links withheld for review).
\else
  The tokenizer, all 16 trained checkpoints (three five-rung seed ladders across Apple MPS and Cloud TPU v5e plus the high-LR control in \texttt{safetensors}, alongside browser-runnable full-precision ONNX exports), the 5-gram baseline, both evaluation axes, the seed-space generator, and every measurement JSON in this paper are publicly available under Apache-2.0 at \url{https://huggingface.co/Ruqiya/ruqlm}, with an interactive in-browser comparison demo at \url{https://ruqlm.web.app}.
\fi
\makeatother

\paragraph{Corpus reproducibility and teacher licensing.}
Because commercial API terms restrict redistributing bulk raw generations as standalone datasets, we release the deterministic seed sampler, prompt templates, and quality-gate pipeline rather than the raw story dump; re-running at $T{=}0.6$ from identical seeds reproduces a statistically matched corpus. ALLaM-2 7B and Qwen3.6-27B use Apache-2.0, while the 8.7\% Llama-3.3-70B batch uses the Llama~3.3 Community License (omitting it leaves an all-Apache-2.0 pipeline).

\makeatletter
\ifacl@anonymize\else
\section*{Acknowledgments}
We thank Google Cloud and the Google Developer Experts program for providing Cloud TPU v5e resources and cloud credits supporting this research.
\fi
\makeatother

\bibliography{refs}

@article{eldan2023tinystories,
  title   = {{TinyStories}: How Small Can Language Models Be and Still Speak Coherent {E}nglish?},
  author  = {Eldan, Ronen and Li, Yuanzhi},
  journal = {arXiv preprint arXiv:2305.07759},
  year    = {2023}
}

@inproceedings{hoffmann2022training,
  title     = {Training Compute-Optimal Large Language Models},
  author    = {Hoffmann, Jordan and Borgeaud, Sebastian and Mensch, Arthur and Buchatskaya, Elena and Cai, Trevor and Rutherford, Eliza and de Las Casas, Diego and Hendricks, Lisa Anne and Welbl, Johannes and Clark, Aidan and others},
  booktitle = {Advances in Neural Information Processing Systems (NeurIPS)},
  volume    = {35},
  pages     = {30016--30030},
  year      = {2022}
}

@article{kaplan2020scaling,
  title   = {Scaling Laws for Neural Language Models},
  author  = {Kaplan, Jared and McCandlish, Sam and Henighan, Tom and Brown, Tom B. and Chess, Benjamin and Child, Rewon and Gray, Scott and Radford, Alec and Wu, Jeffrey and Amodei, Dario},
  journal = {arXiv preprint arXiv:2001.08361},
  year    = {2020}
}

@inproceedings{muennighoff2023scaling,
  title     = {Scaling Data-Constrained Language Models},
  author    = {Muennighoff, Niklas and Rush, Alexander M. and Barak, Boaz and Le Scao, Teven and Tazi, Nouamane and Piktus, Aleksandra and Pyysalo, Sampo and Wolf, Thomas and Raffel, Colin},
  booktitle = {Advances in Neural Information Processing Systems (NeurIPS)},
  volume    = {36},
  year      = {2023}
}

@inproceedings{biderman2023pythia,
  title     = {Pythia: A Suite for Analyzing Large Language Models Across Training and Scaling},
  author    = {Biderman, Stella and Schoelkopf, Hailey and Anthony, Quentin Gregory and Bradley, Herbie and O'Brien, Kyle and Hallahan, Eric and Khan, Mohammad Aflah and Purohit, Shivanshu and Prashanth, USVSN Sai and Raff, Edward and others},
  booktitle = {Proceedings of the 40th International Conference on Machine Learning (ICML)},
  pages     = {2397--2430},
  year      = {2023}
}

@inproceedings{schaeffer2023emergent,
  title     = {Are Emergent Abilities of Large Language Models a Mirage?},
  author    = {Schaeffer, Rylan and Miranda, Brando and Koyejo, Sanmi},
  booktitle = {Advances in Neural Information Processing Systems (NeurIPS)},
  volume    = {36},
  year      = {2023}
}

@inproceedings{yang2022tensor,
  title     = {Tensor Programs {V}: Tuning Large Neural Networks via Zero-Shot Hyperparameter Transfer},
  author    = {Yang, Greg and Hu, Edward J. and Babuschkin, Igor and Sidor, Szymon and Liu, Xiaodong and Farhi, David and Ryder, Nick and Pachocki, Jakub and Chen, Weizhu and Gao, Jianfeng},
  booktitle = {International Conference on Learning Representations (ICLR)},
  year      = {2022}
}

@article{warstadt2020blimp,
  title   = {{BLiMP}: The Benchmark of Linguistic Minimal Pairs for {E}nglish},
  author  = {Warstadt, Alex and Parrish, Alicia and Liu, Haokun and Mohananey, Anhad and Peng, Wei and Wang, Sheng-Fu and Bowman, Samuel R.},
  journal = {Transactions of the Association for Computational Linguistics},
  volume  = {8},
  pages   = {377--392},
  year    = {2020}
}

@inproceedings{zhang2021need,
  title     = {When Do You Need Billions of Words of Pretraining Data?},
  author    = {Zhang, Yian and Warstadt, Alex and Li, Xiaocheng and Bowman, Samuel R.},
  booktitle = {Proceedings of the 59th Annual Meeting of the Association for Computational Linguistics and the 11th International Joint Conference on Natural Language Processing (Volume 1: Long Papers)},
  pages     = {1112--1125},
  year      = {2021}
}

@inproceedings{warstadt2023babylm,
  title     = {Findings of the {BabyLM} Challenge: Sample-Efficient Pretraining on Developmentally Plausible Corpora},
  author    = {Warstadt, Alex and Mueller, Aaron and Choshen, Leshem and Wilcox, Ethan and Zhuang, Chengxu and Ciro, Juan and Mosquera, Rafael and Paranjabe, Bhargavi and Williams, Adina and Linzen, Tal and Cotterell, Ryan},
  booktitle = {Proceedings of the BabyLM Challenge at the 27th Conference on Computational Natural Language Learning (CoNLL)},
  pages     = {1--34},
  year      = {2023}
}

@inproceedings{antoun2020arabert,
  title     = {{AraBERT}: Transformer-based Model for {A}rabic Language Understanding},
  author    = {Antoun, Wissam and Baly, Fady and Hajj, Hazem},
  booktitle = {Proceedings of the 4th Workshop on Open-Source Arabic Corpora and Processing Tools (OSACT4)},
  pages     = {9--15},
  year      = {2020}
}

@inproceedings{antoun2021aragpt2,
  title     = {{AraGPT2}: Pre-Trained Transformer for {A}rabic Language Generation},
  author    = {Antoun, Wissam and Baly, Fady and Hajj, Hazem},
  booktitle = {Proceedings of the Sixth Arabic Natural Language Processing Workshop (WANLP)},
  pages     = {196--207},
  year      = {2021}
}

@inproceedings{abdulmageed2021arbert,
  title     = {{ARBERT} \& {MARBERT}: Deep Bidirectional Transformers for {A}rabic},
  author    = {Abdul-Mageed, Muhammad and Elmadany, AbdelRahim and Nagoudi, El Moatez Billah},
  booktitle = {Proceedings of the 59th Annual Meeting of the Association for Computational Linguistics and the 11th International Joint Conference on Natural Language Processing (Volume 1: Long Papers)},
  pages     = {7088--7105},
  year      = {2021}
}

@inproceedings{nagoudi2023jasmine,
  title     = {{JASMINE}: {A}rabic {GPT} Models for Few-Shot Learning},
  author    = {Nagoudi, El Moatez Billah and Abdul-Mageed, Muhammad and Elmadany, AbdelRahim and Inciarte, Alcides and Khondaker, Md Tawkat Islam},
  booktitle = {Proceedings of the 2023 Conference on Empirical Methods in Natural Language Processing (EMNLP)},
  pages     = {16721--16744},
  year      = {2023}
}

@article{sengupta2023jais,
  title   = {Jais and {Jais-chat}: {A}rabic-Centric Foundation and Instruction-Tuned Open Generative Large Language Models},
  author  = {Sengupta, Neha and Sahu, Sunil Kumar and Jia, Bokang and Katipomu, Satheesh and Li, Haonan and Koto, Fajri and Marshall, William and Gururajan, Reqwan and Qiao, Xudong and Li, Zhiming and others},
  journal = {arXiv preprint arXiv:2308.16149},
  year    = {2023}
}

@inproceedings{huang2024acegpt,
  title     = {{AceGPT}, Localizing Large Language Models in {A}rabic},
  author    = {Huang, Huang and Yu, Fei and Zhu, Jianqing and Sun, Xuening and Cheng, Hao and Song, Dingjie and Chen, Zhihong and Alharthi, Abdulmohsen and An, Bang and He, Juncai and others},
  booktitle = {Proceedings of the 2024 Conference of the North American Chapter of the Association for Computational Linguistics: Human Language Technologies (Volume 1: Long Papers)},
  pages     = {8139--8163},
  year      = {2024}
}

@article{bari2024allam,
  title   = {{ALLaM}: Large Language Models for {A}rabic and {E}nglish},
  author  = {Bari, M Saiful and Alnumay, Yazeed and Alzahrani, Norah A. and Alotaibi, Nouf M. and Alyahya, Hisham A. and AlRashed, Sultan and Al-Twairesh, Nora and Alowisheq, Areeb and Alkhathran, Faisal and Khan, Haidar and others},
  journal = {arXiv preprint arXiv:2407.15390},
  year    = {2024}
}

@inproceedings{habash2007morphology,
  title     = {Morphology, Segmentation, and Part-of-Speech Tagging for Classical {A}rabic},
  author    = {Habash, Nizar and Rambow, Owen and Kiraz, George},
  booktitle = {Proceedings of the 45th Annual Meeting of the Association for Computational Linguistics},
  pages     = {384--391},
  year      = {2007}
}

@book{habash2010introduction,
  title     = {Introduction to {A}rabic Natural Language Processing},
  author    = {Habash, Nizar Y.},
  publisher = {Morgan \& Claypool Publishers},
  series    = {Synthesis Lectures on Human Language Technologies},
  year      = {2010}
}

@inproceedings{pasha2014madamira,
  title     = {{MADAMIRA}: A Fast, Comprehensive Tool for Morphological Analysis and Disambiguation of {A}rabic},
  author    = {Pasha, Arfath and Al-Badrashiny, Mohamed and Diab, Mona and El Kholy, Ahmed and Eskander, Ramy and Habash, Nizar and Pooleery, Manoj and Rambow, Owen and Roth, Ryan},
  booktitle = {Proceedings of the Ninth International Conference on Language Resources and Evaluation (LREC)},
  pages     = {1094--1101},
  year      = {2014}
}

@inproceedings{obeid2020camel,
  title     = {{CAM}e{L} Tools: An Open Source Python Toolkit for {A}rabic Natural Language Processing},
  author    = {Obeid, Ossama and Zalmout, Nasser and Khalifa, Salam and Taji, Dima and Oudah, Mai and Alhafni, Bashar and Inoue, Go and Eryani, Fadhl and Erdmann, Alexander and Habash, Nizar},
  booktitle = {Proceedings of the Twelfth Language Resources and Evaluation Conference (LREC)},
  pages     = {7022--7032},
  year      = {2020}
}

@inproceedings{sennrich2016neural,
  title     = {Neural Machine Translation of Rare Words with Subword Units},
  author    = {Sennrich, Rico and Haddow, Barry and Birch, Alexandra},
  booktitle = {Proceedings of the 54th Annual Meeting of the Association for Computational Linguistics (Volume 1: Long Papers)},
  pages     = {1715--1725},
  year      = {2016}
}

@inproceedings{rust2021good,
  title     = {How Good is Your Tokenizer? On the Monolingual Performance of Multilingual Language Models},
  author    = {Rust, Phillip and Pfeiffer, Jonas and Vuli{\'c}, Ivan and Ruder, Sebastian and Gurevych, Iryna},
  booktitle = {Proceedings of the 59th Annual Meeting of the Association for Computational Linguistics and the 11th International Joint Conference on Natural Language Processing (Volume 1: Long Papers)},
  pages     = {3118--3135},
  year      = {2021}
}

@article{grosz1995centering,
  title   = {Centering: A Framework for Modeling the Local Coherence of Discourse},
  author  = {Grosz, Barbara J. and Joshi, Aravind K. and Weinstein, Scott},
  journal = {Computational Linguistics},
  volume  = {21},
  number  = {2},
  pages   = {203--225},
  year    = {1995}
}

@article{barzilay2008modeling,
  title   = {Modeling Local Coherence: An Entity-Based Approach},
  author  = {Barzilay, Regina and Lapata, Mirella},
  journal = {Computational Linguistics},
  volume  = {34},
  number  = {1},
  pages   = {1--34},
  year    = {2008}
}

@inproceedings{kim2023entity,
  title     = {Entity Tracking in Language Models},
  author    = {Kim, Najoung and Schuster, Sebastian},
  booktitle = {Proceedings of the 61st Annual Meeting of the Association for Computational Linguistics (Volume 1: Long Papers)},
  pages     = {3835--3855},
  year      = {2023}
}

@article{covington2010cutting,
  title   = {Cutting the {G}ordian Knot: The Moving-Average Type--Token Ratio ({MATTR})},
  author  = {Covington, Michael A. and McFall, Joe D.},
  journal = {Journal of Quantitative Linguistics},
  volume  = {17},
  number  = {2},
  pages   = {94--100},
  year    = {2010}
}

@article{mccarthy2010mtld,
  title   = {{MTLD}, vocd-{D}, and {HD-D}: A Validation Study of Sophisticated Approaches to Lexical Diversity Assessment},
  author  = {McCarthy, Philip M. and Jarvis, Scott},
  journal = {Behavior Research Methods},
  volume  = {42},
  number  = {2},
  pages   = {381--392},
  year    = {2010}
}

@inproceedings{zheng2023judging,
  title     = {Judging {LLM}-as-a-Judge with {MT}-Bench and Chatbot Arena},
  author    = {Zheng, Lianmin and Chiang, Wei-Lin and Sheng, Ying and Zhuang, Siyuan and Wu, Zhanghao and Zhuang, Yonghao and Lin, Zi and Li, Zhuohan and Li, Dacheng and Xing, Eric P. and others},
  booktitle = {Advances in Neural Information Processing Systems (NeurIPS)},
  volume    = {36},
  year      = {2023}
}

@article{su2024roformer,
  title   = {{RoFormer}: Enhanced Transformer with Rotary Position Embedding},
  author  = {Su, Jianlin and Ahmed, Murtadha and Lu, Yu and Pan, Shengfeng and Bo, Wen and Liu, Yunfeng},
  journal = {Neurocomputing},
  volume  = {568},
  pages   = {127063},
  year    = {2024}
}

@article{shazeer2020glu,
  title   = {{GLU} Variants Improve Transformer},
  author  = {Shazeer, Noam},
  journal = {arXiv preprint arXiv:2002.05202},
  year    = {2020}
}

@article{grattafiori2024llama3,
  title   = {The {Llama} 3 Herd of Models},
  author  = {Dubey, Abhimanyu and Jauhri, Abhinav and Pandey, Abhinav and Kadian, Abhishek and Al-Dahle, Ahmad and Letman, Aiesha and Mathur, Akhil and Schelten, Alan and Yang, Amy and Fan, Angela and others},
  journal = {arXiv preprint arXiv:2407.21783},
  year    = {2024}
}

@misc{qwen2026,
  title        = {{Qwen3.6-27B}},
  author       = {{Qwen Team}},
  year         = {2026},
  howpublished = {Model release, Alibaba Cloud},
  note         = {Accessed via Groq API as \texttt{qwen/qwen3.6-27b}}
}

\clearpage
\appendix

\section{Experimental and Diagnostic Specifications}\label{app:specs}

\subsection{Corpus generation and quality gates}\label{app:corpus}

\begin{table}[h]\centering\footnotesize
\resizebox{\columnwidth}{!}{%
\begin{tabular}{@{}lr@{}}
\toprule
Corpus statistic & Value \\
\midrule
Accepted stories                    & 50{,}003 \\
Total words (mean / story; / sent.) & 9{,}260{,}702 (185.2; 10.0) \\
Training / validation BPE tokens    & 12{,}800{,}845 / 64{,}325 \\
Held-out BPE fertility (500 stories) & 1.411 tokens / word \\
Unique 8-word story openings        & 88.5\% \\
Non-Arabic/non-Latin characters     & 0 \\
Stories with $\le 2\%$ Latin chars  & 1{,}158 (2.3\%) \\
\bottomrule
\end{tabular}}
\caption{Exact statistics of the filtered 50{,}003-story MSA corpus.}
\label{tab:corpus}
\end{table}

Story prompts are sampled without replacement from nine combinatorial slots: two ordered character roles ($30 \times 29 = 870$ pairs), setting ($20$), plot arc ($16$), moral ($14$), opening directive ($7$), ending style ($5$), prose style ($5$), and five target length bands spanning 80--280 words ($3.41 \times 10^{9}$ unique seed combinations). Teachers generated stories at $T = 0.6, p = 0.95$: \texttt{allam-2-7b} produced 34{,}760 stories ($69.5\%$), \texttt{Qwen3.6-27B} produced 10{,}886 ($21.8\%$), and \texttt{Llama-3.3-70B} produced 4{,}357 ($8.7\%$) in the initial batch. On a 24-seed calibration probe, Qwen3.6-27B produced $0\%$ banned openings vs.\ $12\%$ for ALLaM-2 7B, whereas ALLaM-2 7B achieved $100\%$ script purity vs.\ $92\%$ for Llama-3.3-70B. Gate G1 filtered $16.3\%$ truncated generations missing terminal punctuation or shorter than half the requested band; Gate G2 capped any identical eight-word opening at three stories; Gate G3 fixed the pretraining token budget at $76{,}805{,}070$ tokens ($6\times$ \texttt{train.bin}).

\subsection{Training and cross-hardware hyperparameters}\label{app:train}

All 16 neural checkpoints use pre-RMSNorm ($\epsilon = 10^{-5}$), RoPE ($\theta = 10{,}000$), SwiGLU ($\text{ffn} = 64 \lceil \frac{8d}{3 \cdot 64} \rceil$), context length $512$, dropout $0.0$, and tied input--output embeddings, trained for $9{,}375$ steps at micro-batch $16 \times 512 = 8{,}192$ tokens/step ($76{,}805{,}070$ tokens) using AdamW ($\beta_1 = 0.9, \beta_2 = 0.95$, weight decay $0.1$ on 2D matrices only, $0.0$ on norms), gradient norm clip $1.0$, $2\%$ linear warmup, and cosine decay to $10\%$ of peak $\text{lr} = 6 \times 10^{-4}$ ($\text{lr} = 2 \times 10^{-3}$ for \rung{0.7m}\textsubscript{lr2e-3}). Benchmarking on Apple M2 Max measured $19{,}153$ tok/s in \texttt{float32} vs.\ $13{,}855$ tok/s in \texttt{bfloat16} ($2.3$h for \rung{30m} in seeds 42 and 1337). Seed 2026 trained in \texttt{float32} (\texttt{XLA\_USE\_BF16=0}) on a single Google Cloud TPU v5e chip (\texttt{v5litepod-1}) with PyTorch/XLA 2.5.1, completing all five rungs in $49$ minutes ($13.8$ minutes for \rung{30m}). The count-threshold 5-gram baseline indexes 5-gram, 3-gram, 2-gram, and unigram continuation counts on \texttt{train.bin} (requiring context count $\ge 3$ before backing off) and samples under identical $T = 0.85$ and top-$k = 50$.

\subsection{Lexicon sizes and manual audit breakdown}\label{app:rules}

The syntactically locked agreement rules use closed lexicons of $65$ unambiguous feminine singulars and $49$ unambiguous masculine singulars (after excluding $16$ dual-gender nouns), $48$ regular adjectives, definite noun--adjective triggers following clause boundaries or prepositions/auxiliaries (\arxm{في، إلى، على، مع، كان، كانت}{f\=i, il\=a, `al\=a, ma`a, k\=ana, k\=anat}), and $20$ past intransitive VSO verb pairs. Across all $9.26\text{M}$ corpus words, the eight rules fire at $0.010$/100w ($0.005$ orthographic, $0.005$ agreement). Stem-MATTR-50 strips proclitics (\arxm{وال، فال، بال، كال، لل، ال، و، ف}{wal-, fal-, bil-, kal-, lil-, al-, wa-, fa-}) and pronominal enclitics when $\ge 3$ stem letters remain. Plot-skeleton uniqueness hashes the ordered sequence of up to six discourse connectives per story across $20$ markers.

In the 100-story stratified manual audit ($20$ stories/rung, seed 42), the naming-frame extractor flagged $54$ entities across $41$ stories: $42/54$ ($77.8\%$) single-token proper names, $6/54$ ($11.1\%$) honorific/\emph{kunya} prefixes of multi-word names (\arxm{الآنسة أمل}{al-\=Anisah Amal} and \arxm{أبو حسن}{Ab\=u \d{H}asan}; $88.9\%$ entity-locating precision), and $6/54$ ($11.1\%$) role epithets (\arxm{يدعى النجار}{yud`\=a al-najj\=ar}). Across all $50{,}003$ corpus stories, naming frames introduce $20{,}549$ entities ($26.8\%$ of stories; $36.0\%$--$52.3\%$ in model generations), with rare accusative \emph{tanw\=in-alif} name shifts (\arxm{سعيد/سعيدا}{Sa`\=id/Sa`\=idan}) occurring $\le 5$ times per 300-story run.

\subsection{Sampling prompts and statistical tests}\label{app:protocol}

Each evaluated checkpoint generates $N = 300$ continuations ($30$ per prompt at seed $1234$, $T = 0.85$, top-$k = 50$, $\text{max\_new\_tokens} = 400$, yielding $80.3\%$--$98.7\%$ natural \texttt{</s>} completion across the 16 neural checkpoints) across ten neutral three-word openings:
P1~\arxm{في قرية صغيرة}{f\=i qaryah \d{s}a\dot{g}\=irah};
P2~\arxm{في صباح مشمس}{f\=i \d{s}ab\=a\d{h} mushmis};
P3~\arxm{عند ضفة النهر}{`inda \d{d}iffat al-nahr};
P4~\arxm{في غابة خضراء}{f\=i \dot{g}\=abah kha\d{d}r\=a\/'};
P5~\arxm{بين أشجار البستان}{bayna ashj\=ar al-bust\=an};
P6~\arxm{في بيت قديم}{f\=i bayt qad\=im};
P7~\arxm{تحت شجرة كبيرة}{ta\d{h}ta shajarah kab\=irah};
P8~\arxm{على شاطئ البحر}{`al\=a sh\=a\d{t}i' al-ba\d{h}r};
P9~\arxm{خرج الصغير مبكرا}{kharaja al-\d{s}a\dot{g}\=ir mubakkiran}; and
P10~\arxm{جلست الجدة قرب}{jalasat al-jaddah qurba}.

Confidence intervals use $5{,}000$-resample non-parametric story-level bootstrap ($95\%$ percentile CIs), and hypothesis tests use two-sided $10{,}000$-permutation tests on story-level abandonment counts.

\section{Detailed Numerical Tables}\label{app:tables}

Tables~\ref{tab:lex}--\ref{tab:seed2} report the complete per-checkpoint Axis~1 metrics, disaggregated violation counts across all eight surface checks, Axis~2 bootstrap confidence intervals and memorization rates, survival-curve milestones, and the full three-seed replication across Apple MPS and Google Cloud TPU v5e (including 220-token prefix truncation).

\begin{table}[h]\centering\footnotesize
\resizebox{\columnwidth}{!}{%
\begin{tabular}{@{}lrrrrrrr@{}}
\toprule
System & MATTR & StemM & TTR & Wds & EOS & Ortho & Agree \\
\midrule
5-gram        & 0.949 & 0.939 & 0.892 & 129 & 86\% & 0.001 & 0.000 \\
\midrule
\rung{0.7m}   & 0.844 & 0.826 & 0.699 & 214 & 90\% & 0.017 & 0.030 \\
\rung{2m}     & 0.825 & 0.803 & 0.693 & 195 & 93\% & 0.015 & 0.015 \\
\rung{5m}     & 0.827 & 0.803 & 0.697 & 191 & 92\% & 0.014 & 0.004 \\
\rung{15m}    & 0.832 & 0.808 & 0.701 & 186 & 97\% & 0.002 & 0.007 \\
\rung{30m}    & 0.840 & 0.815 & 0.706 & 190 & 94\% & 0.021 & 0.005 \\
\midrule
\rung{0.7m}\textsubscript{lr2e-3} & 0.838 & 0.818 & 0.704 & 198 & 92\% & 0.035 & 0.017 \\
\emph{Corpus (50k)} & \emph{0.865} & \emph{0.838} & \emph{0.736} & \emph{185} & --- & \emph{0.005} & \emph{0.005} \\
\bottomrule
\end{tabular}}
\caption{Complete Axis~1 breakdown (seed 42, $N{=}300$; MATTR-50 95\% CIs: $[0.839, 0.848]$ at 0.74M vs.\ $[0.835, 0.845]$ at 29.89M; within-story 5-gram repetition $<0.2\%$ and unique openings $93\%$--$99\%$ across all 15 ladder runs).}
\label{tab:lex}
\end{table}

\begin{table}[h]\centering\footnotesize
\resizebox{\columnwidth}{!}{%
\begin{tabular}{@{}lrrrrrrrr@{}}
\toprule
 & \multicolumn{5}{c}{Orthographic} & \multicolumn{3}{c}{Agreement} \\
\cmidrule(lr){2-6}\cmidrule(lr){7-9}
System (words) & \arxm{ة}{-ah} & \arxm{ى}{-\=a} & \arxm{ؤ/ئ}{'} & $3\times$ & \arxm{ال}{al} & Dem & Adj & VSO \\
\midrule
5-gram (38.8k)      &  0 & 0 & 0 & 1 & 0 & 0 & 0 & 0 \\
\rung{0.7m} (64.2k) &  4 & 6 & 0 & 0 & 0 & 9 & 1 & 9 \\
\rung{0.7m}\textsubscript{lr2e-3} (59.3k) & 16 & 5 & 0 & 0 & 0 & 8 & 1 & 1 \\
\rung{5m} (57.4k)   &  3 & 4 & 0 & 1 & 1 & 2 & 0 & 0 \\
\rung{30m} (57.1k)  & 10 & 1 & 0 & 1 & 1 & 3 & 0 & 0 \\
\midrule
\emph{Corpus (9.26M)} & \emph{138} & \emph{45} & \emph{1} & \emph{223} & \emph{9} & \emph{136} & \emph{13} & \emph{282} \\
\bottomrule
\end{tabular}}
\caption{Raw violation counts across all eight Axis~1 checks ($N{=}300$, seed 42; full 50k corpus). Word-initial \arxm{ؤ/ئ}{'} errors are $0$ across all $4{,}800$ neural generations.}
\label{tab:rulebreak}
\end{table}

\begin{table}[h]\centering\footnotesize
\resizebox{\columnwidth}{!}{%
\begin{tabular}{@{}lrrrrrr@{}}
\toprule
System & Aband. & 95\% CI & Ment. & StNam & Plot & Mem12 \\
\midrule
5-gram      & 58.3\% & $[49.8, 66.7]$ & 1.6  & 34.7\% & 76.7\% & 0.03\% \\
\midrule
\rung{0.7m} & 30.9\% & $[24.2, 37.4]$ & 7.1  & 43.7\% & 90.9\% & 0.01\% \\
\rung{2m}   & 12.9\% & $[\phantom{0}8.3, 17.6]$ & 11.5 & 45.7\% & 91.4\% & 0.01\% \\
\rung{5m}   & 16.4\% & $[10.6, 22.4]$ & 9.9  & 38.3\% & 84.7\% & 0.02\% \\
\rung{15m}  &  9.4\% & $[\phantom{0}5.0, 14.3]$ & 11.0 & 38.7\% & 88.6\% & 0.06\% \\
\rung{30m}  &  6.9\% & $[\phantom{0}3.4, 11.1]$ & 9.9  & 36.7\% & 88.5\% & 0.03\% \\
\midrule
\rung{0.7m}\textsubscript{lr2e-3} & 19.9\% & $[14.3, 25.4]$ & 8.8 & 46.0\% & 89.7\% & 0.01\% \\
\emph{Corpus} & \emph{2.1\%} & \emph{$[\phantom{0}1.9, \phantom{0}2.3]$} & \emph{9.8} & \emph{26.8\%} & \emph{88.4\%} & --- \\
\bottomrule
\end{tabular}}
\caption{Complete Axis~2 breakdown (seed 42, $N{=}300$; permutation $p = 0.0001$ for 0.74M vs.\ 29.89M and $p = 0.0004$ for 0.74M\textsubscript{lr2e-3} vs.\ 29.89M). Survival milestones $P(\text{mentions} \ge 5)$: $1.3\%$ (5-gram, $9.1\%$ story span), $43.6\%$ (0.74M, $38.7\%$ span), $61.9\%$ (0.74M\textsubscript{lr2e-3}), $81.1\%$ (29.89M, $67.8\%$ span; $66.0\%$ vs.\ $66.7\%$ corpus at $k \ge 8$), and $88.2\%$ (corpus, $74.6\%$ span).}
\label{tab:coh}
\end{table}

\begin{table}[h]\centering\footnotesize
\resizebox{\columnwidth}{!}{%
\begin{tabular}{@{}lrrrrrrrrr@{}}
\toprule
 & \multicolumn{3}{c}{Aband.\ (\%)} & \multicolumn{3}{c}{Aband.\textsubscript{220}} & \multicolumn{3}{c}{MATTR-50} \\
\cmidrule(lr){2-4}\cmidrule(lr){5-7}\cmidrule(lr){8-10}
Model & s42 & s1337 & s2026 & s42 & s1337 & s2026 & s42 & s1337 & s2026 \\
\midrule
\rung{0.7m} & 30.9 & 20.0 & 29.6 & 30.6 & 21.6 & 32.8 & 0.844 & 0.836 & 0.844 \\
\rung{2m}   & 12.9 & 21.1 & 16.3 & 13.0 & 21.3 & 16.6 & 0.825 & 0.827 & 0.832 \\
\rung{5m}   & 16.4 & 13.9 & 12.8 & 16.5 & 14.0 & 11.2 & 0.827 & 0.816 & 0.826 \\
\rung{15m}  &  9.4 & 10.5 &  9.4 &  9.4 & 10.5 &  9.4 & 0.832 & 0.834 & 0.830 \\
\rung{30m}  &  6.9 &  9.9 &  8.2 &  7.0 & 10.6 &  8.8 & 0.840 & 0.839 & 0.839 \\
\midrule
\emph{Mean $\pm$ SD} & \multicolumn{3}{c}{$26.8{\pm}5.9 \to 8.3{\pm}1.5$} & \multicolumn{3}{c}{$28.3{\pm}5.9 \to 8.8{\pm}1.8$} & \multicolumn{3}{c}{$0.841{\pm}.004 \to 0.839{\pm}.001$} \\
\bottomrule
\end{tabular}}
\caption{Three-seed replication across Apple MPS (s42: $p = 0.0001$; s1337: $p = 0.0089$) and Google Cloud TPU v5e (s2026: $p = 0.0001$; 95\% CIs at s2026: $[23.0, 36.1]$ at 0.74M to $[4.4, 12.5]$ at 29.89M; Surf.\ Err at s2026: $0.050, 0.033, 0.026, 0.016, 0.023$), plus 220-token prefix truncation (Aband.\textsubscript{220}). Verbatim 12-word overlap at 29.89M is $0.03\%, 0.09\%, 0.09\%$ across the three seeds ($1.15\%$--$1.53\%$ 8-word overlap vs.\ $2.23\%$ for 5-gram).}
\label{tab:seed2}
\end{table}

\end{document}